\documentclass[11pt]{article}

\usepackage[preprint]{acl}

\usepackage{times}
\usepackage{latexsym}
\usepackage[T1]{fontenc}
\usepackage[utf8]{inputenc}
\usepackage{microtype}
\usepackage{inconsolata}
\usepackage{graphicx}
\usepackage{booktabs}
\usepackage{array}
\usepackage{amsmath}
\usepackage{amssymb}
\usepackage{xcolor}
\usepackage{multirow}
\usepackage{subcaption}
\usepackage{tikz}
\usetikzlibrary{arrows.meta}

\newcommand{\TRshareMin}{12}        
\newcommand{\TRshareMax}{37}        
\newcommand{\SameWrongMin}{68}      
\newcommand{\SameWrongMax}{92}
\newcommand{\NumDatasets}{13}
\newcommand{\NumLangPairs}{8}
\newcommand{\NumTestItems}{40{,}042}

\newcommand{\UDCoverEM}{0.04}       
\newcommand{\DevDualUDCgain}{0.047} 
\newcommand{\DevDualEMgain}{0.007}  
\newcommand{\DevGemmaFone}{0.525}   
\newcommand{\DevKevNineRawFone}{0.521}

\newcommand{\FeightFone}{0.597}

\newcommand{\FthirtytwoFone}{0.605}

\newcommand{\HAgainX}{0.139}
\newcommand{\HAciX}{[0.091, 0.192]}
\newcommand{\HAgainS}{0.116}
\newcommand{\HAciS}{[0.080, 0.157]}
\newcommand{\HAciThree}{[0.090, 0.194]}

\newcommand{\HBgainX}{0.030}
\newcommand{\HBciX}{[$-$0.005, 0.068]}
\newcommand{\HBgainS}{0.072}
\newcommand{\HBciS}{[0.029, 0.127]}
\newcommand{\HBciThree}{[$-$0.010, 0.073]}
\newcommand{\HBplusp}{0.0459}
\newcommand{\HCgainMin}{0.063}
\newcommand{\HCgainMax}{0.094}

\newcommand{\LFgain}{0.043}
\newcommand{\LFci}{[0.032, 0.057]}
\newcommand{\ADDgain}{0.037}
\newcommand{\ADDci}{[0.025, 0.052]}
\newcommand{\HEspearman}{0.934}

\newcommand{\RzeroMeanFive}{0.489}

\newcommand{\RzeroDualMeanFive}{0.532}

\newcommand{\RtwoKeightMeanFive}{0.556}

\newcommand{\RtwoKthirtytwoMeanFive}{0.569}

\newcommand{\RtwoKtwokMeanFive}{0.579}

\newcommand{\RtwoKtwokKevNine}{0.623}

\newcommand{\LoRAKevFour}{0.589}
\newcommand{\MeanFiveVsEncKeight}{0.075}
\newcommand{\MeanFiveVsEncKeightci}{[0.048, 0.105]}
\newcommand{\MeanFiveVsEncKthirtytwo}{$-$0.006}
\newcommand{\MeanFiveVsEncKthirtytwoci}{[$-$0.038, 0.026]}
\newcommand{\XLMRkeight}{0.458}

\newcommand{\XLMRkthirtytwo}{0.540}

\newcommand{\XLMRjointkthirtytwo}{0.575}

\newcommand{\SetFitkeight}{0.442}

\newcommand{\SetFitjointkeight}{0.481}

\newcommand{\SetFitkthirtytwo}{0.492}

\newcommand{\SetFitjointkthirtytwo}{0.533}

\newcommand{\XLMRtwok}{0.566}

\newcommand{\XLMRfull}{0.606}

\newcommand{\StabSDsone}{0.004}
\newcommand{\StabSDxlmr}{0.025}
\newcommand{\StabSDsetfit}{0.024}
\newcommand{\StabSDsoneKeight}{0.012}
\newcommand{\StabSDxlmrKeight}{0.024}
\newcommand{\StabSDsetfitKeight}{0.018}
\newcommand{\StabMaxXlmr}{0.094}
\newcommand{\ECEraw}{0.084--0.283}
\newcommand{\ECErefit}{0.067--0.116}

\newcommand{\AblZMeanFive}{0.489}
\newcommand{\AblZFlag}{0.542}
\newcommand{\AblEnZeroMeanFive}{0.519}
\newcommand{\AblEnZeroFlag}{0.551}
\newcommand{\AblLFMeanFive}{0.532}
\newcommand{\AblLFFlag}{0.574}
\newcommand{\AblFLoMeanFive}{0.531}
\newcommand{\AblFLoFlag}{0.587}
\newcommand{\AblFLeMeanFive}{0.562}
\newcommand{\AblFLeFlag}{0.585}
\newcommand{\AblFLMeanFive}{0.569}
\newcommand{\AblFLFlag}{0.605}
\newcommand{\AblFLoKeightMeanFive}{0.517}
\newcommand{\AblFLoKeightFlag}{0.574}
\newcommand{\AblFLeKeightMeanFive}{0.548}
\newcommand{\AblFLeKeightFlag}{0.580}
\newcommand{\AblFLKeightMeanFive}{0.556}
\newcommand{\AblFLKeightFlag}{0.597}

\newcommand{\TaskSentXeight}{+0.163}
\newcommand{\TaskSentSeight}{+0.124}
\newcommand{\TaskSentNthirtytwo}{117}
\newcommand{\TaskSentXthirtytwo}{+0.061}
\newcommand{\TaskSentSthirtytwo}{+0.074}

\newcommand{\TaskHateXeight}{+0.123}
\newcommand{\TaskHateSeight}{+0.109}
\newcommand{\TaskHateNthirtytwo}{113}
\newcommand{\TaskHateXthirtytwo}{+0.040}
\newcommand{\TaskHateSthirtytwo}{+0.060}

\newcommand{\TaskIntentXeight}{+0.142}
\newcommand{\TaskIntentSeight}{+0.119}
\newcommand{\TaskIntentNthirtytwo}{570}
\newcommand{\TaskIntentXthirtytwo}{$-$0.018}
\newcommand{\TaskIntentSthirtytwo}{+0.090}

\newcommand{\TestGPUh}{13.4}

\newcommand{\DevRefitFixPers}{14.7}
\newcommand{\DevRefitFixTR}{20.8}
\newcommand{\DevTransFixTR}{49.7}
\newcommand{\DevTransFixPers}{4.4}
\newcommand{\DevNewErrRefit}{9.6}
\newcommand{\DevNewErrTrans}{17.8}

\newcommand{\DevTVZ}{0.230}
\newcommand{\DevTVFLo}{0.173}

\newcommand{\PFkev}{0.622}

\newcommand{\PFmeanFive}{0.581}

\newcommand{\PFcompXval}{0.622}
\newcommand{\PFmarginX}{0.001}
\newcommand{\PFmarginXci}{[$-$0.037, 0.042]}
\newcommand{\PFmeanFiveMarginX}{$-$0.040}
\newcommand{\PFmeanFiveMarginXci}{[$-$0.072, $-$0.006]}
\newcommand{\PFwinsX}{six}
\newcommand{\PFsdX}{0.019}

\newcommand{\PFmarginS}{0.054}
\newcommand{\PFmarginSci}{[$-$0.003, 0.131]}

\newcommand{\PFsdS}{0.011}
\newcommand{\PFsdKev}{0.006}
\newcommand{\PFsdXraw}{0.027}
\newcommand{\PFsdSraw}{0.014}
\newcommand{\PFdevXjoint}{0.633}
\newcommand{\PFdevXraw}{0.591}
\newcommand{\PFdevSjoint}{0.591}
\newcommand{\PFdevSraw}{0.547}
\newcommand{\PFlabelsMin}{256}
\newcommand{\PFlabelsMax}{1,582}

\newcommand{\PFiclDual}{0.567}

\newcommand{\PFqwenRefit}{0.585}

\newcommand{\PFkevRefitEight}{0.593}

\newcommand{\PFdualVsZero}{0.037}
\newcommand{\PFdualVsZeroci}{[$-$0.005, 0.080]}
\newcommand{\PForigVsZero}{0.055}
\newcommand{\PForigVsZeroci}{[$-$0.010, 0.112]}
\newcommand{\PFdualVsOrig}{0.042}
\newcommand{\PFdualVsOrigci}{[0.009, 0.086]}
\newcommand{\PFdualVsRefit}{$-$0.018}
\newcommand{\PFdualVsRefitci}{[$-$0.051, 0.015]}
\newcommand{\PFdualVsKev}{$-$0.025}
\newcommand{\PFdualVsKevci}{[$-$0.062, 0.007]}

\newcommand{\PFzeroVsRzero}{$-$0.004}
\newcommand{\PFzeroVsRzeroci}{[$-$0.019, 0.012]}

\newcommand{\PFiclScored}{37,784}

\newcommand{\PFiclHours}{4.2}

\newcommand{\PFiclDualTok}{2,364}

\newcommand{\PFzeroDualTok}{233}
\newcommand{\PFrefitWins}{seven}

\providecommand{\FeightFone}{\tbd}
\providecommand{\FthirtytwoFone}{\tbd}

\providecommand{\HAgainX}{\tbd}
\providecommand{\HAciX}{\tbd}
\providecommand{\HAgainS}{\tbd}
\providecommand{\HAciS}{\tbd}

\providecommand{\HBplusp}{\tbd}
\providecommand{\HBgainX}{\tbd}
\providecommand{\HBciX}{\tbd}
\providecommand{\HBgainS}{\tbd}
\providecommand{\HBciS}{\tbd}
\providecommand{\HAciThree}{\tbd}
\providecommand{\HBciThree}{\tbd}
\providecommand{\HCgainMin}{\tbd}
\providecommand{\HCgainMax}{\tbd}

\providecommand{\LFgain}{\tbd}
\providecommand{\LFci}{\tbd}
\providecommand{\ADDgain}{\tbd}
\providecommand{\ADDci}{\tbd}
\providecommand{\HEspearman}{\tbd}

\providecommand{\RzeroMeanFive}{\tbd}
\providecommand{\RzeroDualMeanFive}{\tbd}

\providecommand{\RtwoKeightMeanFive}{\tbd}
\providecommand{\RtwoKthirtytwoMeanFive}{\tbd}

\providecommand{\LoRAKevFour}{\tbd}
\providecommand{\MeanFiveVsEncKeight}{\tbd}
\providecommand{\MeanFiveVsEncKeightci}{\tbd}
\providecommand{\MeanFiveVsEncKthirtytwo}{\tbd}
\providecommand{\MeanFiveVsEncKthirtytwoci}{\tbd}
\providecommand{\XLMRkeight}{\tbd}
\providecommand{\XLMRkthirtytwo}{\tbd}
\providecommand{\XLMRjointkthirtytwo}{\tbd}
\providecommand{\XLMRtwok}{\tbd}
\providecommand{\XLMRfull}{\tbd}
\providecommand{\SetFitkeight}{\tbd}
\providecommand{\SetFitjointkeight}{\tbd}
\providecommand{\SetFitkthirtytwo}{\tbd}
\providecommand{\SetFitjointkthirtytwo}{\tbd}
\providecommand{\AblZMeanFive}{\tbd}
\providecommand{\AblEnZeroMeanFive}{\tbd}
\providecommand{\AblLFMeanFive}{\tbd}
\providecommand{\AblFLoMeanFive}{\tbd}
\providecommand{\AblFLeMeanFive}{\tbd}
\providecommand{\AblFLMeanFive}{\tbd}
\providecommand{\AblZFlag}{\tbd}
\providecommand{\AblEnZeroFlag}{\tbd}
\providecommand{\AblLFFlag}{\tbd}
\providecommand{\AblFLoFlag}{\tbd}
\providecommand{\AblFLeFlag}{\tbd}
\providecommand{\AblFLFlag}{\tbd}
\providecommand{\AblFLoKeightMeanFive}{\tbd}
\providecommand{\AblFLeKeightMeanFive}{\tbd}
\providecommand{\AblFLKeightMeanFive}{\tbd}
\providecommand{\AblFLoKeightFlag}{\tbd}
\providecommand{\AblFLeKeightFlag}{\tbd}
\providecommand{\AblFLKeightFlag}{\tbd}
\providecommand{\StabSDsone}{\tbd}
\providecommand{\StabSDxlmr}{\tbd}
\providecommand{\StabSDsetfit}{\tbd}
\providecommand{\StabSDsoneKeight}{\tbd}
\providecommand{\StabSDxlmrKeight}{\tbd}
\providecommand{\StabSDsetfitKeight}{\tbd}
\providecommand{\StabMaxXlmr}{\tbd}
\providecommand{\ECEraw}{\tbd}
\providecommand{\ECErefit}{\tbd}

\providecommand{\TestGPUh}{\tbd}
\providecommand{\RtwoKtwokMeanFive}{\tbd}
\providecommand{\RtwoKtwokKevNine}{\tbd}
\providecommand{\DevRefitFixPers}{\tbd}
\providecommand{\DevRefitFixTR}{\tbd}
\providecommand{\DevTransFixTR}{\tbd}
\providecommand{\DevTransFixPers}{\tbd}
\providecommand{\DevNewErrRefit}{\tbd}
\providecommand{\DevNewErrTrans}{\tbd}

\providecommand{\TaskSentNthirtytwo}{\tbd}
\providecommand{\TaskSentXeight}{\tbd}
\providecommand{\TaskSentSeight}{\tbd}
\providecommand{\TaskSentXthirtytwo}{\tbd}
\providecommand{\TaskSentSthirtytwo}{\tbd}

\providecommand{\TaskHateNthirtytwo}{\tbd}
\providecommand{\TaskHateXeight}{\tbd}
\providecommand{\TaskHateSeight}{\tbd}
\providecommand{\TaskHateXthirtytwo}{\tbd}
\providecommand{\TaskHateSthirtytwo}{\tbd}

\providecommand{\TaskIntentNthirtytwo}{\tbd}
\providecommand{\TaskIntentXeight}{\tbd}
\providecommand{\TaskIntentSeight}{\tbd}
\providecommand{\TaskIntentXthirtytwo}{\tbd}
\providecommand{\TaskIntentSthirtytwo}{\tbd}

\providecommand{\DevTVZ}{\tbd}
\providecommand{\DevTVFLo}{\tbd}

\newcommand{\sone}{System One}
\newcommand{\method}{Translate and Refit}

\title{When Do System One Models Pay Off? Diagnosing and Adapting\\Typed Decision Models for Code-Mixed Classification}

\author{%
  BHVSP Subrahmanyam\textsuperscript{1} \quad
  Neeraj Choudhary\textsuperscript{2} \quad
  C Krishna Mohan\textsuperscript{3} \\[0.5ex]
  \normalfont\small \textsuperscript{1}\,MU-VT Interdisciplinary Advanced Research Centre for Transformative Technologies, \\
  \normalfont\small Mahindra University, India \\
  \normalfont\small \textsuperscript{2}\,Department of Computer Science and Engineering, Mahindra University, India \\
  \normalfont\small \textsuperscript{3}\,Department of Computer Science and Engineering, Indian Institute of Technology Hyderabad, India
}

\hypersetup{
  pdfauthor={BHVSP Subrahmanyam, Neeraj Choudhary, C Krishna Mohan},
  pdftitle={When Do System One Models Pay Off? Diagnosing and Adapting Typed Decision Models for Code-Mixed Classification}
}

\begin{document}
\maketitle

\begin{abstract}
Typed decision models, often called \sone{} models, return a probability for each of several described options, so they need no training labels. With a few labels, practitioners could instead fine-tune a small encoder. We ask when the typed model pays off, using \NumDatasets{} code-mixed classification datasets in \NumLangPairs{} language pairs. English versions of the messages fix only \TRshareMin--\TRshareMax\% of zero-shot errors. On multiclass tasks, most errors that persist repeat the same wrong label, suggesting the models misapply labels more often than they misread text. We therefore propose \method{}, which keeps the model frozen: it re-centres the option scores on unlabelled text or refits them on a few labelled examples, and adds an English translation alongside the original message for reading errors. Under a pre-specified protocol on 11 target datasets, Kev-9B with \method{} beats tuned XLM-R and SetFit by 13.9 and 11.6 macro-F1 points with 8 labels per class. With 32, it is non-inferior to both encoders at a one-point margin and about six times more stable across label draws. Encoders trained on full training sets still win on several hate and offence datasets, so typed models pay off most when labels are scarce.
\end{abstract}

\section{Introduction}
\label{sec:intro}

Typed decision models, often called \sone{} models, take a state, a question and a list of described options, and return a probability for every option in a single query \citep{typesafe2026jev}. Several open models now share this interface \citep{kev2026,jev9b2026,decider2026,nirnaya2026,laya2026}. Because the options carry the task, such a model can classify without any training labels. A practitioner who can collect a few labels, however, might instead fine-tune a small encoder. We ask when the typed model is the better choice.

\begin{figure*}[t]
\centering
\input{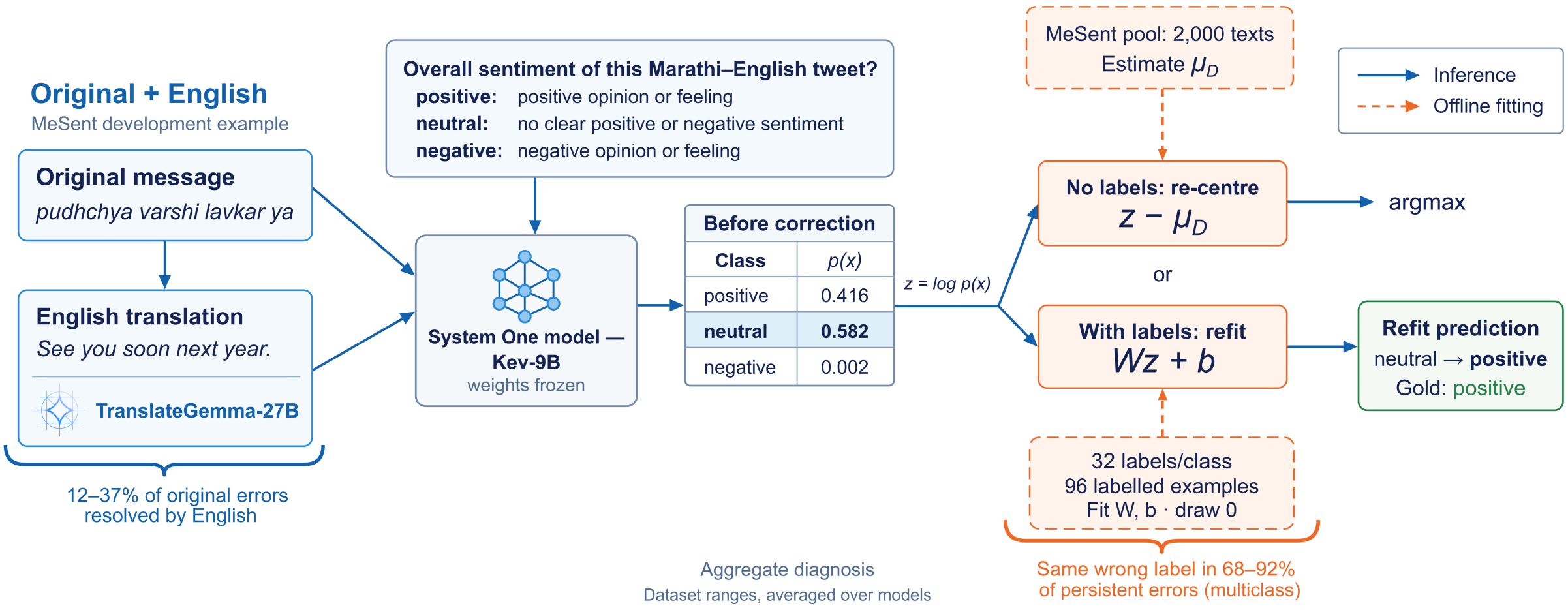}
\caption{\method{} with Kev-9B on a MeSent development example; the refit uses 32 labels per class and the prompt wording is abbreviated.}
\label{fig:overview}
\end{figure*}

We study this question on code-mixed classification. Code-mixed social-media text is usually romanized, switches between a lower-resource language and English within a sentence, and comes with dataset-specific label taxonomies. Large language models lose accuracy on it \citep{zhang-etal-2023-multilingual,yang2025codemixbench}, while fine-tuned multilingual encoders are strong when labels are plentiful \citep{khanuja-etal-2020-gluecos,aguilar-etal-2020-lince}.

We first compare zero-shot predictions on original messages and on English versions of them. Across \NumDatasets{} datasets, most errors persist in English, often with the same wrong label, which suggests that the models misapply the labels more often than they misread the text. Our hypothesis is therefore that correcting the output scores, with an English translation added to the input, makes a frozen typed model competitive when labels are scarce: with 8 labels per class it should beat tuned encoders, and with 32 it should lose at most one macro-F1 point to them.

We test this hypothesis with \method{} (Figure~\ref{fig:overview}), which keeps the model frozen. The model reads the original message followed by its English translation, and its option scores are re-centred on unlabelled text when there are no labels, or refitted with an affine map when there are a few. We compare the result with tuned XLM-R and SetFit at matched label budgets, under a protocol fixed before the adapted systems were tested. Our contributions are:
\begin{itemize}
\item a diagnosis of \sone{} errors on \NumDatasets{} code-mixed datasets, which separates errors that an English version resolves from errors that persist across languages, and finds that most are of the second kind;
\item \method{}, a correction that needs only output probabilities, with controlled comparisons showing that the translation and the refit address different errors and that the translation still helps after the refit;
\item a matched-budget comparison with tuned encoders, which finds a large advantage for \sone{} models with 8 labels per class and a loss of at most one point with 32, together with lower variance across label draws and a higher inference cost.
\end{itemize}

\section{Related Work}
\label{sec:related}

Classification from label descriptions predates typed decision models: entailment-based classifiers and task-aware representations score labels by their meaning \citep{yin-etal-2019-benchmarking,halder-etal-2020-task}. Typed decision models make this interface explicit and return a distribution over described options in a single query \citep{typesafe2026jev}. Across text classification, fine-tuned small models often beat zero-shot prompted LLMs \citep{bucher2024finetuned,vajjala2025textclassification}, but published evaluations of decision models are mostly zero-shot. To our knowledge, no study has compared a decision model given a small label budget with a tuned task-specific encoder.

For code-mixed text, benchmarks and shared tasks established fine-tuned multilingual encoders as the strong baseline \citep{khanuja-etal-2020-gluecos,aguilar-etal-2020-lince,patwa-etal-2020-semeval,chakravarthi-etal-2021-findings}, and prompted open LLMs still trail them \citep{zhang-etal-2023-multilingual,kodali2025merging}. Code-mixed versions of English test sets lower LLM accuracy \citep{yang2025codemixbench,mohamed2026lost}, while embedding English in text of another language often raises it \citep{mohamed2026lost}. Translating the input into English is a common remedy for code-mixed and multilingual classification \citep{gautam-etal-2021-translate,artetxe-etal-2023-revisiting,bell2025translate}, and giving a model the input in two languages can help or interfere \citep{mu2024parallel,mitra2026language}. \citet{mitra2026language} also sort examples by whether English or bilingual input repairs them, on multiple-choice benchmarks in languages other than English. We apply a similar split to the errors of typed decision models on code-mixed text.

Label bias can be removed without labels by calibrating on content-free, batch or in-domain inputs \citep{zhao2021calibrate,zhou2024batch,fei-etal-2023-mitigating}. A few labels support affine recalibration \citep{kull2019dirichlet}, SetFit \citep{tunstall2022setfit} or parameter-efficient fine-tuning \citep{hu2022lora}, while full fine-tuning can vary widely across random seeds \citep{dodge2020fine,mosbach2021stability}. We ask which of these a typed decision model needs, using the error diagnosis to choose among them, and whether they make it competitive with encoders at the same label budgets.

\section{Datasets and Models}
\label{sec:data}

We use \NumDatasets{} human-labelled code-mixed datasets with \NumTestItems{} test messages in total (Appendix~\ref{app:data}). Four are sentiment datasets: SentiMix Hinglish and Spanglish \citep{patwa-etal-2020-semeval}, the latter in its LinCE release \citep{aguilar-etal-2020-lince}, MeSent for Marathi--English \citep{chavan2023myboli} and DravidianCodeMix Tamil sentiment \citep{chakravarthi-etal-2020-corpus,chakravarthi2022dravidiancodemix}. Six cover hate, offence and aggression: DravidianCodeMix Tamil offensive language \citep{chakravarthi-etal-2021-findings,chakravarthi2022dravidiancodemix}, BanTH for Bengali \citep{haider2025banth}, RUHSOLD for Roman Urdu \citep{rizwan-etal-2020-hate}, TRAC-1 for Hindi \citep{kumar-etal-2018-benchmarking,kumar-etal-2018-aggression}, Filipino hate speech \citep{cabasag2019hate} and EkoHate for Yoruba and Nigerian Pidgin \citep{ilevbare2024ekohate}. Three come from task-oriented dialogue: Hinglish-TOP with 64 intents \citep{agarwal2023hinglishtop}, CSTOP for Spanish--English with the 20 intents of its test set \citep{einolghozati-etal-2021-el}, and the English--Hindi turns of X-RiSAWOZ, labelled with 12 domains and \emph{general} \citep{moradshahi-etal-2023-x}. Most messages are romanized.

Our main results average macro-F1 over 11 target datasets with equal weight. We chose them with the zero-shot diagnosis of Section~\ref{sec:diagnosis}, as the datasets on which at least 15\% of errors are translation-resolvable, before developing any remedy. The other two are EkoHate, whose messages are mostly English, and SentiMix Spanglish, whose other language is high-resource; Appendix~\ref{app:results} reports all 13.

A \sone{} model, in this paper, is any model with the typed interface: it receives the message as the state, a question and the labels as described options, and it returns one probability per option. We evaluate five. Kev-9B \citep{kev2026} adds a LoRA adapter and a pointer head over the options to Qwen3.5-9B-Base, and we also use a training-free option readout of the same base model. Decider-4B \citep{decider2026} and Nirṇaya \citep{nirnaya2026} are decision-trained 4B decoders, and Laya \citep{laya2026} is a multilingual encoder. Each dataset becomes one typed question whose options carry descriptions written from its annotation guidelines (Appendix~\ref{app:models}). Nirṇaya cannot be run on Hinglish-TOP because the question and its 64 described options exceed the model's maximum input length, so means over the five models use four there.

The baselines are XLM-R-large \citep{conneau-etal-2020-unsupervised}, fine-tuned per dataset with a recipe tuned to converge at small budgets, and SetFit with a LaBSE body \citep{tunstall2022setfit,feng-etal-2022-language}. Both are also trained on the original message together with the English translation that our method uses: SetFit at both labelled budgets and XLM-R at 32 labels per class. As references, we report XLM-R trained on a pool of up to 2,000 labels and on the full training sets, and a prompted Gemma-3-27B \citep{gemma2025gemma3} on development data (Appendix~\ref{app:baselines}).

\section{Where Do the Errors Come From?}
\label{sec:diagnosis}

To see why \sone{} models fail on code-mixed text, we compare each zero-shot prediction on the original message with the prediction on an English version of the same message. The English version is the human-written twin for Hinglish-TOP and X-RiSAWOZ and a TranslateGemma-27B translation \citep{translategemma2026} elsewhere, and Appendix~\ref{app:translation} checks its quality. An error is translation-resolvable if the model is wrong on the original and right in English, and persistent if it is wrong in both. The categories are operational: an error that survives a change of language suggests a decision error but does not prove one.

\begin{figure}[t]
\centering
\includegraphics[width=\linewidth]{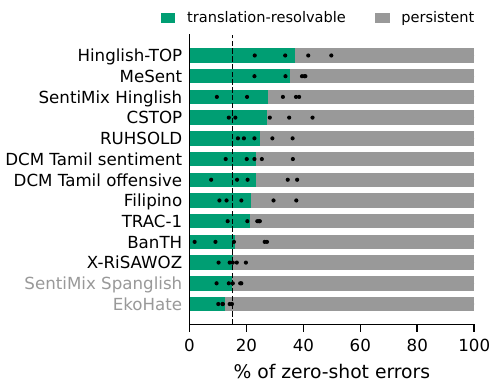}
\caption{Errors resolved by an English version.}
\label{fig:diag}
\end{figure}

Most errors persist (Figure~\ref{fig:diag}). Averaged over the five models, only \TRshareMin--\TRshareMax\% of errors are translation-resolvable, depending on the dataset, and persistent errors are at least half of every model's errors on every dataset. The resolvable share is highest on Hinglish-TOP and MeSent and lowest on EkoHate, whose messages are mostly English.

The persistent errors look like decision errors. On datasets with more than two labels, \SameWrongMin--\SameWrongMax\% of the errors made in both languages receive the same wrong label twice. Models also favour some labels regardless of the message; Nirṇaya, for instance, predicts \emph{not Tamil} for over three quarters of Tamil messages. Many other errors fall on the boundaries that each dataset draws between its labels. On EkoHate, RUHSOLD and TRAC-1, 33--44\% of errors confuse neighbouring subtypes such as abusive, hateful and contempt, and merging the subtypes raises macro-F1 from 0.34 to 0.66 on EkoHate and from 0.36 to 0.69 on RUHSOLD. On the sentiment datasets, only 8--16\% of errors swap positive and negative.

Word removal places much of the label signal in the non-English words: on BanTH, RUHSOLD and TRAC-1, removing the English words costs at most 0.02 macro-F1 on average. On Hinglish-TOP, the messages a model gets wrong also have hidden states less similar to those of their human English twins (Appendix~\ref{app:diagnosis}).

The diagnosis motivates two corrections: adjusting the output scores for label bias and dataset-specific boundaries, and adding English to help the model read the non-English words. \method{} combines them without changing the model.

\section{\method{}}
\label{sec:method}

A \sone{} model maps a state $x$ and a question with options $1,\dots,K$ to a probability vector $p(x)$. \method{} changes the state and post-processes $\log p(x)$, and the model itself stays frozen (Figure~\ref{fig:overview}).

\subsection{Reading the translation}

The combined input is the original message followed by its English translation, produced once per message by TranslateGemma-27B; ``with English'' in our tables refers to this input. The translation gives an English reading of romanized native words, and the original keeps words that the translation may alter or drop. On development data, the combined input beats both texts alone on average, and Section~\ref{sec:payoff} repeats this comparison on test. Label budgets and development splits are defined in Section~\ref{sec:protocol}.

\subsection{Correcting the scores}

Without labels, we correct label bias, the model's average preference for some labels. Let $\mu_D$ be the mean log-probability vector over unlabelled in-domain messages of dataset $D$, such as its training texts without their labels. We predict $\arg\max_k \, [\log p_k(x) - \mu_{D,k}]$, a form of contextual, domain-context and batch calibration \citep{zhao2021calibrate,fei-etal-2023-mitigating,zhou2024batch}. On development data, this re-centring beats prior re-estimation with EM \citep{saerens2002adjusting} by \UDCoverEM{} macro-F1. It is also what lets the combined input pay off without labels: the combined input gains \DevDualUDCgain{} with re-centring but only \DevDualEMgain{} with EM.

With $k$ labelled examples per class, we also adapt the decision boundaries. We fit
\begin{equation}
\hat{y}(x) = \arg\max_k \, \big[ W \log p(x) + b \big]_k
\end{equation}
by multinomial logistic regression on the log-probabilities, which is Dirichlet calibration \citep{kull2019dirichlet}, with an added $L_2$ penalty that pulls $W$ toward the identity. A bias-only variant fixes $W$ to the identity. Development data chooses the variant and the penalty for each budget (Appendix~\ref{app:refit}). Because the intercept absorbs the re-centring offset, the refit uses the raw log-probabilities. It takes seconds on a CPU, and one deployed model can serve many tasks with a small matrix per task. When the weights are available, a LoRA adapter \citep{hu2022lora} can be trained instead; we train one shared adapter for Kev-4B on 32 labels per class from every dataset and report it as a reference.

\subsection{What each step fixes}

\begin{figure}[t]
\centering
\includegraphics[width=\linewidth]{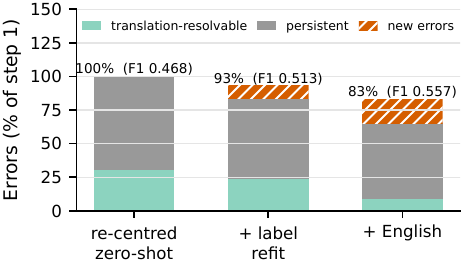}
\caption{Error transitions on development data.}
\label{fig:errors}
\end{figure}

Figure~\ref{fig:errors} follows the errors of the re-centred zero-shot model on the selection half of the development data, with 32 labels per class, averaged over the five models and five label draws; each error keeps the category it had at the start. The translation is targeted. After the refit, it corrects a further \DevTransFixTR\% of the translation-resolvable errors but only \DevTransFixPers\% of the persistent ones. The refit acts more broadly. It corrects \DevRefitFixTR\% of the translation-resolvable and \DevRefitFixPers\% of the persistent errors, and it brings the predicted label shares closer to the gold shares, lowering their total-variation distance from \DevTVZ{} to \DevTVFLo. Both steps also create new errors, \DevNewErrRefit\% of the initial errors after the refit and \DevNewErrTrans\% after both steps, fewer than they remove. Table~\ref{tab:examples} gives one example of each kind of correction. Only the translation reveals that \emph{dusra gaana} means the next song. The translation turns \emph{sleep} into \emph{silent}, so the original is needed to keep the gold label. And a model that answers \emph{get alarm} in both languages is corrected by the refit.

\begin{table*}[t]
\centering
\setlength{\tabcolsep}{5pt}
\begin{tabular}{@{}>{\raggedright\arraybackslash}p{2.2cm}>{\raggedright\arraybackslash}p{3.45cm}>{\raggedright\arraybackslash}p{3.45cm}>{\raggedright\arraybackslash}p{2.25cm}>{\raggedright\arraybackslash}p{2.75cm}@{}}
\toprule
Correction & Message & English translation & Wrong & Right \\
\midrule
Translation needed & dusra gaana play kare & play the next song. & play music & skip track music \\
Original needed & Pon mi teléfono en sleep & Put my phone on silent. & mute volume & sleep \\
Refit needed & mujhe party reminder ki details dekhne do & Let me see the details of the party reminder. & get alarm & get reminder \\
\bottomrule
\end{tabular}

\caption{Three development examples of the corrections in Figure~\ref{fig:errors}.}
\label{tab:examples}
\end{table*}

\section{Experimental Protocol}
\label{sec:protocol}

Labelled examples come from a pool of up to 2,000 messages per dataset, drawn from the official training split after removing any overlap with development and test sets. A budget of $k$ labels per class draws up to $k$ examples of each class, so rare classes may contribute fewer (Appendix~\ref{app:labels}). We use budgets of 0, 8 and 32 labels per class. At 8 and 32, the encoders and \sone{} refits share three label draws, and the refits use two further draws. The budgets count training labels only. Development data of about 1,000 labelled messages per dataset is split into a tuning half and a selection half, and the refits and the encoders use it in the same way, to tune settings and to choose among variants.

On the selection half, we chose one flagship per budget among the five models and the two refit variants; at both budgets it is Kev-9B with the affine refit and the combined input. We chose the stronger input variant of each encoder in the same way: at 8 labels per class XLM-R on the original input and SetFit with English, and at 32 both encoders with English (Appendix~\ref{app:protocol}). Our two hypotheses concern the mean over the 11 target datasets:
\begin{itemize}
\item[H1] With 8 labels per class, the flagship beats both encoders.
\item[H2] With 32 labels per class, the flagship loses at most one macro-F1 point to either encoder.
\end{itemize}
If H2 holds, superiority at 32 labels per class is tested next. H1 and H2 form one family with Holm's correction \citep{holm1979simple} at a one-sided level of 0.025. A secondary family of seven tests covers the improvement of each model over its re-centred zero-shot baseline and the benefit of adding the translation with and without labels.

Every system, label draw, hypothesis and analysis in the main test run was fixed in a hashed file before any test score of an adapted system was computed, and the test predictions were scored once. Before that, the test sets were used only for the zero-shot diagnosis of Section~\ref{sec:diagnosis}. We report macro-F1 averaged over label draws, with 95\% intervals from a paired bootstrap over datasets and messages that holds the draws fixed (Appendix~\ref{app:protocol}).

\section{When Do \sone{} Models Pay Off?}
\label{sec:payoff}

\begin{figure}[t]
\centering
\includegraphics[width=\linewidth]{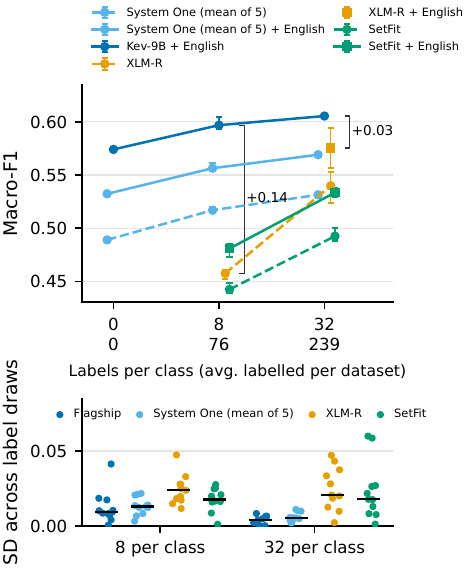}
\caption{Test accuracy and variation across label draws.}
\label{fig:learning}
\end{figure}

\begin{table}[t]
\centering
\begin{tabular}{@{}lc@{}}
\toprule
System & Macro-F1 $\uparrow$ \\
\midrule
\multicolumn{2}{@{}l}{\textit{No labels}} \\
\sone{}, mean of five & \RzeroMeanFive \\
\quad with English & \textbf{\RzeroDualMeanFive} \\
\midrule
\multicolumn{2}{@{}l}{\textit{8 labels per class}} \\
XLM-R & \XLMRkeight \\
SetFit & \SetFitkeight \\
SetFit with English & \SetFitjointkeight \\
\sone{}, mean of five & \RtwoKeightMeanFive \\
Kev-9B & \textbf{\FeightFone} \\
\midrule
\multicolumn{2}{@{}l}{\textit{32 labels per class}} \\
XLM-R & \XLMRkthirtytwo \\
XLM-R with English & \XLMRjointkthirtytwo \\
SetFit & \SetFitkthirtytwo \\
SetFit with English & \SetFitjointkthirtytwo \\
\sone{}, mean of five & \RtwoKthirtytwoMeanFive \\
Kev-9B & \textbf{\FthirtytwoFone} \\
Kev-4B, shared adapter & \LoRAKevFour \\
\midrule
\multicolumn{2}{@{}l}{\textit{Pool of up to 2,000 labels}} \\
XLM-R, original input & \XLMRtwok \\
\sone{}, mean of five & \RtwoKtwokMeanFive \\
Kev-9B & \textbf{\RtwoKtwokKevNine} \\
\midrule
\multicolumn{2}{@{}l}{\textit{Full training sets}} \\
XLM-R, original input & \XLMRfull \\
\bottomrule
\end{tabular}
\caption{Test macro-F1 on the 11 target datasets.}
\label{tab:main}
\end{table}

\begin{table}[t]
\centering
\begin{tabular}{@{}lccc@{}}
\toprule
 & \multicolumn{3}{c}{Labels per class} \\
\cmidrule(l){2-4}
Input & 0 & 8 & 32 \\
\midrule
\multicolumn{4}{@{}l}{\textit{Mean of five models}} \\
Original & \AblZMeanFive & \AblFLoKeightMeanFive & \AblFLoMeanFive \\
English only & \AblEnZeroMeanFive & \AblFLeKeightMeanFive & \AblFLeMeanFive \\
Both & \textbf{\AblLFMeanFive} & \textbf{\AblFLKeightMeanFive} & \textbf{\AblFLMeanFive} \\
\midrule
\multicolumn{4}{@{}l}{\textit{Kev-9B}} \\
Original & \AblZFlag & \AblFLoKeightFlag & \AblFLoFlag \\
English only & \AblEnZeroFlag & \AblFLeKeightFlag & \AblFLeFlag \\
Both & \textbf{\AblLFFlag} & \textbf{\AblFLKeightFlag} & \textbf{\AblFLFlag} \\
\bottomrule
\end{tabular}
\caption{Input ablations on test.}
\label{tab:ablation}
\end{table}

\begin{figure*}[t]
\centering
\includegraphics[width=\textwidth]{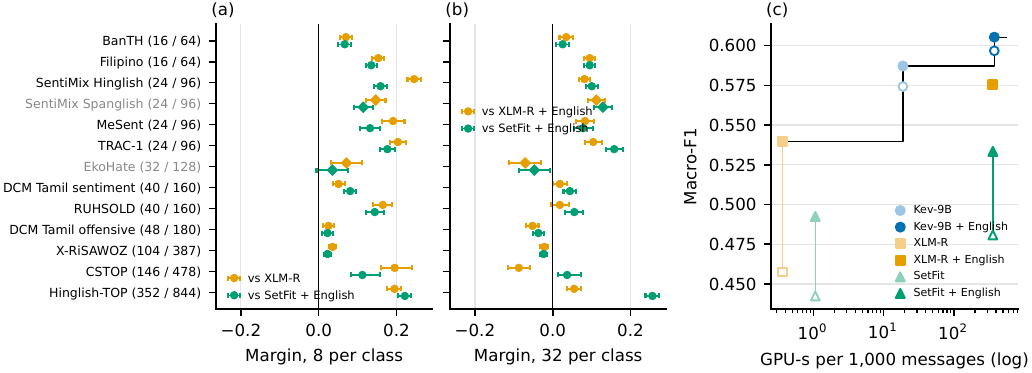}
\caption{Per-dataset margins over the encoders (a, b) and cost against accuracy (c) on test.}
\label{fig:margins}
\end{figure*}

\begin{table}[t]
\centering
\setlength{\tabcolsep}{3pt}
\begin{tabular}{@{}lcccc@{}}
\toprule
 & \multicolumn{2}{c}{8 per class} & \multicolumn{2}{c}{32 per class} \\
\cmidrule(lr){2-3}\cmidrule(l){4-5}
Task & XLM-R & SetFit & XLM-R & SetFit \\
\midrule
Sentiment (3) & \TaskSentXeight & \TaskSentSeight & \TaskSentXthirtytwo & \TaskSentSthirtytwo \\
Hate (5) & \TaskHateXeight & \TaskHateSeight & \TaskHateXthirtytwo & \TaskHateSthirtytwo \\
Dialogue (3) & \TaskIntentXeight & \TaskIntentSeight & \TaskIntentXthirtytwo & \TaskIntentSthirtytwo \\
\bottomrule
\end{tabular}
\caption{Kev-9B margins over the encoders by task.}
\label{tab:tasktype}
\end{table}

\subsection{Accuracy across label budgets}

Table~\ref{tab:main} and the upper panel of Figure~\ref{fig:learning} give the results. The rows without labels use re-centring, and the labelled \sone{} rows use the refit with the combined input, except for the shared adapter. At 8 and 32 labels per class, all rows average the three shared label draws (two runs for the adapter), and the larger-budget references are single runs. Without labels the encoders cannot be trained at all, while re-centring with the English translation lifts the five-model mean from \RzeroMeanFive{} to \RzeroDualMeanFive.

With 8 labels per class, Kev-9B reaches \FeightFone{}. It leads XLM-R by \HAgainX{} \HAciX{} and SetFit with English by \HAgainS{} \HAciS{}, which confirms H1. With 32 labels per class the encoders catch up. Kev-9B reaches \FthirtytwoFone{} and leads XLM-R with English by \HBgainX{} \HBciX{} and SetFit with English by \HBgainS{} \HBciS{}. A loss of more than one point is ruled out, which confirms H2, but superiority over both encoders is not established (one-sided $p = \HBplusp$).

With a pool of up to 2,000 labels, Kev-9B reaches \RtwoKtwokKevNine{} and XLM-R \XLMRtwok{}. XLM-R trained on the full training sets, with thousands of labels for most datasets, reaches \XLMRfull{} and leads Kev-9B at 32 labels per class on BanTH and RUHSOLD, with 0.775 and 0.747 against 0.562 and 0.522. These single reference runs are descriptive and vary by dataset (Appendix~\ref{app:results}). Two descriptive experiments, run after the frozen test under a separately fixed protocol, extend the comparison (Appendix~\ref{app:postfreeze}). With 128 labels per class, Kev-9B and XLM-R with English both reach \PFkev{}, so the margin of Kev-9B over the stronger encoder goes from \HAgainS{} at 8 labels per class to \HBgainX{} at 32 and \PFmarginX{} at 128. Using up to 48 demonstrations in the prompt from the first draw at 8 labels per class, Qwen3.5-9B-Base reaches \PFiclDual{} with English, compared with \PFqwenRefit{} for its refit, and reads about ten times as many input tokens.

The five-model mean, an average over models rather than an ensemble, is \MeanFiveVsEncKeight{} \MeanFiveVsEncKeightci{} ahead of the stronger encoder at 8 labels per class, and the difference at 32 is \MeanFiveVsEncKthirtytwo{} \MeanFiveVsEncKthirtytwoci{}. With 32 labels per class, \method{} improves every model over its re-centred zero-shot baseline, by \HCgainMin{} to \HCgainMax{} macro-F1, and all five improvements survive the secondary Holm correction. The shared Kev-4B adapter, which needs the model weights, reaches \LoRAKevFour{}.

\subsection{What each part contributes}

Table~\ref{tab:ablation} compares the three inputs under re-centring without labels and under the refit with labels. Adding the English translation to the original message helps without labels, by \LFgain{} \LFci{}, and it still helps after the refit with 32 labels per class, by \ADDgain{} \ADDci{}. Both gains pass the secondary Holm correction, so the translation and the refit are complementary. The combined input also beats the translation alone at every budget, by 0.007 to 0.013 for the five-model mean and by 0.017 to 0.023 for Kev-9B, so keeping the original message matters. The gain from the translation follows the diagnosis: across the 13 datasets, the gain without labels correlates with the translation-resolvable share measured on development data (Spearman \HEspearman{}, exploratory, permutation $p < 0.001$).

\subsection{Results by dataset and task}

Figure~\ref{fig:margins}a and~b show the margins per dataset, ordered by the number of labelled examples that 32 labels per class provide, and Table~\ref{tab:tasktype} groups them by task, with offence and aggression counted as hate. With 8 labels per class, Kev-9B leads both encoders on every task type, by 0.11 to 0.16. With 32, it stays ahead on sentiment and hate, where this budget gives an encoder about \TaskSentNthirtytwo{} and \TaskHateNthirtytwo{} labelled examples per dataset. On the dialogue datasets the budget gives about \TaskIntentNthirtytwo{}, and XLM-R with English is slightly ahead. Task type, label inventory and the number of labelled examples vary together here, so these comparisons are descriptive.

\subsection{Stability, calibration and cost}

Across the three paired draws at 32 labels per class, the mean per-dataset standard deviation of macro-F1 is \StabSDsone{} for Kev-9B, against \StabSDxlmr{} for XLM-R and \StabSDsetfit{} for SetFit (Figure~\ref{fig:learning}, lower panel). At 8 labels per class it is \StabSDsoneKeight{}, against \StabSDxlmrKeight{} and \StabSDsetfitKeight{}. For an encoder, which examples get labelled matters a great deal: tuned XLM-R moves by up to \StabMaxXlmr{} macro-F1 on a single dataset between draws. \method{} also narrows the spread of expected calibration error \citep{guo2017calibration} across the five models, from \ECEraw{} for the zero-shot models to \ECErefit{}, with the largest drops for the worst-calibrated models (Appendix~\ref{app:calibration}).

The price is inference cost (Figure~\ref{fig:margins}c). The full Kev-9B pipeline costs about 380 GPU-seconds per 1,000 messages, of which 359 go to the translation. Encoders that read the same translation pay about 360, while XLM-R and SetFit on the original messages cost 0.36 and 1.1. Without translation, Kev-9B costs 19 GPU-seconds per 1,000 messages against 97 for a prompted Gemma-3-27B, at nearly the same development macro-F1 (\DevKevNineRawFone{} against \DevGemmaFone{}). Appendix~\ref{app:negative} reports the other adaptations we explored on development data, among them glosses, normalized spellings, latent interventions and routing.

\section{Conclusion}
\label{sec:conclusion}

Typed decision models are a practical alternative to fine-tuned encoders when labels are scarce. On code-mixed classification, most of their errors look like decision errors rather than reading errors. Two corrections that leave the model frozen, reading an English translation next to the original message and refitting the option scores on a few labels, are enough to beat tuned encoders with 8 labels per class and to stay within one point of them with 32. The advantage narrows as labels accumulate, and encoders trained on thousands of labels remain the better and cheaper choice for some tasks. More broadly, our results suggest that diagnosing where a general-purpose model fails is a useful way to choose among existing corrections, and that many errors of typed decision models can be fixed at the output, without retraining.

\section*{Limitations}

The translation step needs a 27B-parameter translator, which dominates inference cost. Our error categories are operational and depend on translation quality, and the diagnosis that selected the target datasets used the test sets. The label budgets count training labels only, while the refits and the encoders also use the same labelled development data for tuning and selection. The comparison rests on three paired label draws, five open models and 13 datasets.

\section*{Ethical Considerations}

Six of our datasets contain hate speech, abuse or aggression. We use only existing public datasets under their original licences and collect no new annotations. Machine translation can lose offensive content because slurs often lack direct equivalents and safety-tuned translators may decline toxic input \citep{bell2025translate}. Our main systems therefore keep the original message in the input, English-only inputs appear only as controls, and we report results for each hate and offence dataset separately. Automated moderation can harm the communities whose language mixing these models handle worst, and we recommend deferring uncertain cases to human moderators. We will release our code, prompts, translations and frozen protocol files.

\bibliography{refs}

\appendix

\section{Datasets}
\label{app:data}

Table~\ref{tab:data} lists the 13 datasets. Training counts are the official training split after removing messages that also occur in a development or test set of any of our datasets. Two messages count as the same if they match after Unicode normalization, case folding and removal of URLs and user handles, if they match after also removing punctuation, or if their character trigram overlap (Jaccard) is at least 0.9. For SentiMix Spanglish, we use the LinCE development split as our test set, because LinCE's test labels are not public. Of its texts, 94.0\% also occur in the SemEval-2020 training data, so we removed 1,815 training messages that matched the test set, plus 14 that matched the development set. Its development sample comes from the SemEval-2020 development split. The labelled pools of up to 2,000 messages per dataset are drawn from these cleaned training sets, and the unlabelled texts used for re-centring are training texts without their labels. Development samples come from the official development splits, with the sizes given in Table~\ref{tab:data}. They are stratified by label and divided into a tuning half and a selection half with the same label distribution. Text normalization and label maps follow each dataset's release, and we repaired a character-encoding error in the SentiMix Hinglish files. Every dataset is used under the terms of its release.

\begin{table*}[t]
\centering
\begin{tabular}{@{}lllrrrr@{}}
\toprule
Dataset & Language & Task & Labels & Train & Dev & Test \\
\midrule
SentiMix Hinglish & Hindi & sentiment & 3 & 13,887 & 1,000 & 3,000 \\
SentiMix Spanglish & Spanish & sentiment & 3 & 10,173 & 1,000 & 1,859 \\
MeSent & Marathi & sentiment & 3 & 9,386 & 1,000 & 1,250 \\
DravidianCodeMix sentiment & Tamil & sentiment & 5 & 30,512 & 1,000 & 4,402 \\
DravidianCodeMix offensive & Tamil & offence & 6 & 30,411 & 1,000 & 4,392 \\
BanTH & Bengali & hate & 2 & 29,746 & 1,000 & 3,735 \\
RUHSOLD & Urdu & hate & 5 & 6,187 & 1,000 & 2,003 \\
TRAC-1 & Hindi & aggression & 3 & 11,755 & 1,000 & 2,164 \\
Filipino hate speech & Tagalog & hate & 2 & 9,474 & 1,000 & 4,232 \\
EkoHate & Yoruba, Pidgin & hate & 4 & 2,278 & 334 & 682 \\
Hinglish-TOP & Hindi & intent & 64 & 2,323 & 1,043 & 6,513 \\
CSTOP & Spanish & intent & 20 & 3,741 & 532 & 1,167 \\
X-RiSAWOZ & Hindi & domain & 13 & 598 & 1,000 & 4,643 \\
\midrule
Total & & & & 160,471 & 11,909 & 40,042 \\
\bottomrule
\end{tabular}
\caption{The 13 datasets; each language is mixed with English.}
\label{tab:data}
\end{table*}

The overlap audit in Table~\ref{tab:leakage} counts exact and near-duplicate matches between every training text we use and every test set.

\begin{table*}[t]
\centering
\begin{tabular}{lcccc}
\toprule
Training source & Exact & No punct. & Jaccard & Embedding \\
\midrule
Labelled pools (13 $\times$ 2,000) & 0 & 0 & 0 & 353 \\
Adapter training (32 per class, two draws) & 0 & 0 & 0 & 144 \\
Full training sets (XLM-R) & 0 & 0 & 0 & 1007 \\
\bottomrule
\end{tabular}
\caption{Overlap of training texts with the test sets.}
\label{tab:leakage}
\end{table*}

\section{Label Budgets}
\label{app:labels}

A budget of $k$ labels per class draws up to $k$ messages of each class from the labelled pool, without replacement and with a fixed seed per draw. Classes with fewer than $k$ pool messages contribute all they have, and classes absent from the pool contribute none. Seven of the 64 Hinglish-TOP intents never occur in its pool. All systems use the same draws: draw $d$ of a \sone{} refit and draw $d$ of an encoder see the same labelled messages. Table~\ref{tab:labelcounts} gives the actual number of labelled messages per dataset at each budget.

\begin{table*}[t]
\centering
\begin{tabular}{@{}lcccccc@{}}
\toprule
 & & \multicolumn{2}{c}{Labelled examples} & & \multicolumn{2}{c}{Development} \\
\cmidrule(lr){3-4}\cmidrule(l){6-7}
Dataset & Classes & at 8 & at 32 & Absent & Tuning & Selection \\
\midrule
SentiMix Hinglish & 3 & 24 & 96 & 0 & 500 & 500 \\
SentiMix Spanglish & 3 & 24 & 96 & 0 & 500 & 500 \\
MeSent & 3 & 24 & 96 & 0 & 500 & 500 \\
DCM Tamil sentiment & 5 & 40 & 160 & 0 & 500 & 500 \\
DCM Tamil offensive & 6 & 48 & 180 & 0 & 500 & 500 \\
BanTH & 2 & 16 & 64 & 0 & 500 & 500 \\
RUHSOLD & 5 & 40 & 160 & 0 & 500 & 500 \\
TRAC-1 & 3 & 24 & 96 & 0 & 500 & 500 \\
Filipino & 2 & 16 & 64 & 0 & 500 & 500 \\
EkoHate & 4 & 32 & 128 & 0 & 167 & 167 \\
Hinglish-TOP & 64 & 352 & 844 & 7 & 522 & 521 \\
CSTOP & 20 & 146 & 478 & 0 & 266 & 266 \\
X-RiSAWOZ & 13 & 104 & 387 & 0 & 500 & 500 \\
\bottomrule
\end{tabular}
\caption{Labelled examples and development sizes per dataset.}
\label{tab:labelcounts}
\end{table*}

\section{Models and Questions}
\label{app:models}

We call a model a \sone{} model if it has the typed interface: a state, a question, a list of options with descriptions, and one probability per option as output. Kev-9B and Kev-4B add a LoRA adapter and a pointer head over the options to Qwen3.5-9B-Base and Qwen3.5-4B-Base. The Qwen3.5-9B readout scores the option letters of the same backbone without decision training. Decider-4B and Nirṇaya are decision-trained 4B decoders. Laya-multilingual is an encoder that scores each option against the state. JEV-9B and the Laya router, which routes each input to one of several Laya checkpoints, appear only in the zero-shot results. We use each model's released weights, interface and calibration, with one forward pass per message and greedy readout. Revisions and file hashes are part of the frozen protocol files.

Each dataset becomes one typed question. The instruction names the task and the language pair, and each option has a one-line description written from the dataset's annotation guidelines. For SentiMix Hinglish the instruction is ``What is the overall sentiment of this social-media post (written in Hindi--English code-mixed language)?'', with the options \emph{positive} (``the message expresses a positive opinion, feeling or attitude''), \emph{neutral} (``the message expresses no clear positive or negative sentiment (factual, mixed-neutral or unclear)'') and \emph{negative} (``the message expresses a negative opinion, feeling or attitude''). Every model sees all options in a fixed base order.

\section{Translation}
\label{app:translation}

TranslateGemma-27B \citep{translategemma2026} translates every message once into English. It runs in 8-bit precision with its own chat template, the dataset's language as the source language, greedy decoding, and at most $\min(256, 3n+16)$ new tokens for a source of $n$ tokens. The input is the raw message exactly as the classifiers see it. The combined input places the original message first and the translation after it on a new line, as ``(English: \ldots)''. Translation takes 0.36 GPU-seconds per message on one A100.

Before any model saw a translation, we fixed two automatic checks per language. At most 10\% of outputs may copy the source, and at least 80\% must read as English according to a word-level language tagger. TranslateGemma passes both in all eight languages, with at most 2.3\% copies and at least 97\% English. Against the human English twins, its chrF \citep{popovic-2015-chrf} is 71.6 on Hinglish-TOP and 76.1 on X-RiSAWOZ. The X-RiSAWOZ figure is optimistic, because its code-mixed text was itself machine-translated from those English sentences and then edited. Conventional translation systems were much weaker on this input. IndicTrans2 \citep{gala2023indictrans2} failed the checks for Bengali, Marathi, Tamil and Urdu. NLLB-1.3B \citep{nllb2022} failed them for Marathi, Tamil, Urdu, Tagalog and Yoruba--Pidgin. In both cases the systems often copied or transliterated the message instead of translating it. In the zero-shot diagnosis they did not improve any model on average. Table~\ref{tab:translation} reports the English source used in the diagnosis and the translation-resolvable share per dataset.

\begin{table}[t]
\centering
\begin{tabular}{@{}lcc@{}}
\toprule
Dataset & English source & Share \\
\midrule
Hinglish-TOP & human & 0.370 \\
MeSent & machine & 0.354 \\
SentiMix Hinglish & machine & 0.277 \\
CSTOP & machine & 0.273 \\
RUHSOLD & machine & 0.249 \\
DCM Tamil sentiment & machine & 0.235 \\
DCM Tamil offensive & machine & 0.234 \\
Filipino & machine & 0.217 \\
TRAC-1 & machine & 0.213 \\
BanTH & machine & 0.160 \\
X-RiSAWOZ & human & 0.152 \\
SentiMix Spanglish & machine & 0.149 \\
EkoHate & machine & 0.125 \\
\bottomrule
\end{tabular}
\caption{Translation-resolvable errors.}
\label{tab:translation}
\end{table}

\section{Refit Details}
\label{app:refit}

Let $z(x) = \log p(x) \in \mathbb{R}^K$ be the model's log-probabilities. Re-centring predicts $\arg\max_k \, [z_k(x) - \mu_{D,k}]$, where $\mu_D$ is the mean of $z$ over up to 2,000 unlabelled training texts of dataset $D$, computed for the same input view. It uses no labels and no test inputs.

The affine refit computes scores $s(x) = (I + A)\, z(x) + b$ and predicts $\arg\max_k s_k(x)$. We minimize the mean cross-entropy over the labelled draw plus $\lambda \lVert A \rVert_F^2$, so the penalty pulls the map toward the identity. The intercept is not penalized, except for classes absent from the draw, whose intercepts keep the penalty so that they stay finite. The bias-only refit fixes $A = 0$. We use L-BFGS-B with at most 500 iterations and gradient tolerance $10^{-7}$, starting from $A = 0$ and $b = 0$, that is, from the model's own scores. The penalty $\lambda \in \{10^{-5}, 10^{-4}, \ldots, 1\}$ and the class weighting (none or balanced) are chosen once per model, variant, input and budget, by the mean gain over the 11 target datasets on the tuning half of the development data. Ties go to the larger penalty. For Kev-9B with the combined input, tuning selected $\lambda = 1$ at both 8 and 32 labels per class.

Re-centring is redundant under the affine refit, because $(I + A)(z - \mu) + b = (I + A) z + b'$ with $b' = b - (I + A)\mu$. A refit on re-centred scores and a refit on raw scores therefore describe the same family of maps, although the penalty on the intercepts of missing classes can make the fitted solutions differ slightly. On development data the two differ by at most 0.003 macro-F1. The offsets also barely depend on the input view: re-centring the combined input with offsets computed on the original input changes macro-F1 by 0.005.

\section{Shared Adapter}
\label{app:lora}

The shared adapter is a LoRA \citep{hu2022lora} of rank 16, $\alpha = 32$ and no dropout. It is attached to the attention and MLP projections of Kev-4B layers 4--16, about 13.2M parameters, and the model's own decision head stays frozen. It is trained on one shuffled stream of the 32-labels-per-class draws of all 13 datasets, with the original input only. We use AdamW with learning rate $10^{-4}$, no weight decay, 5\% warm-up, a constant schedule, gradient clipping at 1.0, an effective batch of 16 messages and bf16 precision. Training stops early on the mean tuning-half macro-F1 over the 13 datasets, evaluated ten times per run, with patience 3. One run takes 28 minutes on an A100. We trained two adapters on draws 0 and 1 and report their mean.

\section{Baselines}
\label{app:baselines}

XLM-R-large gets a linear classification head and is fine-tuned per dataset with cross-entropy. We use AdamW ($\beta = (0.9, 0.999)$, $\epsilon = 10^{-6}$, weight decay 0.01 except for biases and layer norms), batch 16, at most 128 tokens for the original input or 256 with English, gradient clipping at 1.0 and bf16 autocast. At 8 and 32 labels per class, the learning rate is chosen per dataset from $\{1, 3, 5\} \times 10^{-5}$ on the tuning half. Training runs for the smaller of 60 epochs and 1,000 steps, and we keep the checkpoint with the best tuning-half macro-F1, evaluated twenty times per run. This recipe was tuned on development data; a simpler recipe with a fixed learning rate and at most 300 steps reached only 0.36 macro-F1 at 32 labels per class, against 0.54. For the 2,000-message pools and the full training sets, we use learning rates $\{2, 3\} \times 10^{-5}$, 10\% warm-up with linear decay, and 10 epochs for the pools or 5 epochs capped at 6,000 steps for the full sets. Early stopping uses a patience of four evaluations, counted from the end of warm-up.

SetFit uses the LaBSE sentence encoder \citep{feng-etal-2022-language} and version 1.2.0 of the setfit library. It trains on 20 positive and 20 negative pairs per training message with a cosine-similarity loss for one epoch, with batch 16 and learning rate $2 \times 10^{-5}$, and fits a logistic-regression head. Body training is capped at 2,000 steps. The cap binds for Hinglish-TOP at 32 and 128 labels per class and for CSTOP at 128. Classes absent from a draw receive probability zero.

For the encoders with English, the training and test inputs are the same combined text that the \sone{} models read. Test predictions come from retraining runs with the same draws, seeds and settings, which predict the development and test sets together and reproduce the earlier development predictions, exactly for XLM-R and to within 0.0005 macro-F1 per dataset for SetFit.

The prompted reference is Gemma-3-27B in 8-bit precision. It reads the same question and scores the option letters zero-shot, and it reaches \DevGemmaFone{} macro-F1 on the selection half of the development data.

\section{Protocol and Statistics}
\label{app:protocol}

The study began with a zero-shot diagnosis of eight \sone{} models on the test sets and on English versions of them, which determined the 11 target datasets; the development splits and label pools were fixed at the same time. All remedies were then developed on development data, with the tuning half choosing settings and the selection half choosing systems. Before any test score of an adapted system was computed, the frozen protocol fixed every system, baseline, label draw, hypothesis and analysis in the main test run, and the test predictions were scored once. The protocol files record hashes of the code, data views, label draws, fitted maps and adapters.

The two primary hypotheses form one family with Holm's correction at a one-sided level of 0.025. The first is that, at 8 labels per class, the flagship system beats both encoders. The second is that, at 32 labels per class, it loses at most one macro-F1 point to either encoder. This one-point margin is our own choice: we call two systems comparable only if a loss of more than one point is ruled out. If the second hypothesis holds, superiority at 32 labels per class is tested next, at the same Holm-adjusted level assigned to the non-inferiority test. A claim about both encoders is tested as an intersection, so its p-value is the larger of the two. The secondary family contains seven tests with Holm's correction: five model-specific improvements of \method{} at 32 labels per class over the re-centred zero-shot model, one benefit of adding the English translation without labels, and one benefit of adding it after the refit. Other contrasts are descriptive. The correlation between the development-measured translation-resolvable share and the test gain from the translation is reported as exploratory, with a permutation p-value.

The flagship for each budget was chosen on the selection half among the five models and the two refit variants, all with the combined input. The comparator for each encoder family was its variant with the highest selection-half mean among the variants with three label draws at that budget. For XLM-R these were the original input at 8 labels per class, and the original or combined input at 32. For SetFit they were the original or combined input at both budgets. English-only encoders were not eligible. Table~\ref{tab:selection} lists the candidates and the choices.

\begin{table*}[t]
\centering
\begin{tabular}{lcccc}
\toprule
Model & 8 affine & 8 bias & 32 affine & 32 bias \\
\midrule
Kev-9B & \textbf{0.580} & 0.579 & \textbf{0.591} & 0.586 \\
Qwen3.5-9B readout & 0.568 & 0.564 & 0.575 & 0.569 \\
Decider-4B & 0.578 & 0.572 & 0.588 & 0.583 \\
Nirṇaya & 0.535 & 0.535 & 0.555 & 0.541 \\
Laya & 0.456 & 0.440 & 0.475 & 0.456 \\
\bottomrule
\end{tabular}

\vspace{4pt}

\begin{tabular}{lccc}
\toprule
Budget & Encoder & Chosen input & Selection half \\
\midrule
8 per class & XLM-R & original & 0.469 \\
8 per class & SetFit & original + English & 0.486 \\
32 per class & XLM-R & original + English & 0.571 \\
32 per class & SetFit & original + English & 0.550 \\
\bottomrule
\end{tabular}
\caption{Flagship and comparator selection.}
\label{tab:selection}
\end{table*}

Intervals and p-values come from one shared set of 10,000 bootstrap replicates. Each replicate resamples the target datasets with replacement, treating the two DravidianCodeMix datasets as one cluster because they share messages. It then resamples messages within each dataset, using the same indices for every system and draw. It computes macro-F1 per draw, averages over draws, then over models where applicable, then over datasets. The p-value for a null value $\theta_0$ is $(1 + \#\{\Delta^* \le \theta_0\})/(B + 1)$. These intervals are conditional on the label draws. As a sensitivity check, we also resample the three paired draws in each replicate, which gives intervals of \HAciThree{} for the first primary comparison and \HBciThree{} for the second. Table~\ref{tab:hypotheses} lists every pre-specified test. For the two primary tests it shows the encoder comparison with the larger p-value.

\begin{table*}[t]
\centering
\setlength{\tabcolsep}{4pt}
\begin{tabular}{@{}p{5.1cm}ccccc@{}}
\toprule
Hypothesis & Estimate & 95\% CI & p & Null & Resampled draws \\
\midrule
8 per class: flagship beats both encoders & +0.139 & [0.091, 0.192] & 0.0001 & rejected & [0.090, 0.194] \\
32 per class: flagship non-inferior to both encoders, margin 0.01 & +0.030 & [$-$0.005, 0.068] & 0.0129 & rejected & [$-$0.010, 0.073] \\
affine refit + English beats re-centring (Kev-9B) & +0.063 & [0.041, 0.097] & 0.0001 & rejected & -- \\
affine refit + English beats re-centring (Qwen3.5-9B readout) & +0.072 & [0.042, 0.111] & 0.0001 & rejected & -- \\
affine refit + English beats re-centring (Decider-4B) & +0.074 & [0.056, 0.095] & 0.0001 & rejected & -- \\
affine refit + English beats re-centring (Nirṇaya) & +0.093 & [0.058, 0.140] & 0.0001 & rejected & -- \\
affine refit + English beats re-centring (Laya) & +0.094 & [0.054, 0.145] & 0.0001 & rejected & -- \\
combined input with re-centring beats re-centred original & +0.043 & [0.032, 0.057] & 0.0001 & rejected & -- \\
English adds to the affine refit & +0.037 & [0.025, 0.052] & 0.0001 & rejected & -- \\
32 per class: flagship beats both encoders & +0.030 & [$-$0.005, 0.068] & 0.0459 & not rejected & -- \\
\bottomrule
\end{tabular}
\caption{Frozen hypothesis tests.}
\label{tab:hypotheses}
\end{table*}

\section{Diagnosis Details}
\label{app:diagnosis}

The error split uses each model's zero-shot predictions on the original messages and on the English versions, with the shipped calibration. The translation-resolvable share of a dataset is the mean over the five models of the share of original-text errors that are correct on the English version. It ranges from 0.125 on EkoHate to 0.370 on Hinglish-TOP. For the five models, persistent errors are at least half of all errors on every dataset.

We compared hidden states of each code-mixed message with those of its human English twin using linear CKA \citep{kornblith2019similarity} of mean-pooled states, computed with the unbiased HSIC estimator \citep{song2012feature}. On Hinglish-TOP, messages that a model gets wrong are less aligned with their twins than messages it gets right, at every depth from about a quarter of the network onward. The gap is 0.05--0.09 for the decoder models and larger for Laya. X-RiSAWOZ shows no such gap, which fits its twins being the source text of a machine translation.

Two slice comparisons are exploratory. They use 95\% bootstrap intervals per model and dataset, without correction for multiple comparisons. Messages written almost entirely in the non-English language, with over 80\% non-English words, score lower than messages with 40--60\% non-English words in 19 of 59 model--dataset pairs and higher in one. Where both scripts occur, romanized messages score lower than native-script ones in 7 of 20 pairs and higher in one.

Removing words shows where the label signal sits. Dropping the non-English words costs every model 0.04--0.18 macro-F1 on SentiMix. Dropping the English words costs 0.31--0.36 on average on the three dialogue datasets, whose labels are often named by English words such as alarm or weather. On BanTH, RUHSOLD and TRAC-1 it costs at most 0.02 on average. Label collapse is common in the zero-shot models: Nirṇaya predicts \emph{not Tamil} for 76--78\% of Tamil messages, against 4--5\% in the gold labels.

\section{Full Results}
\label{app:results}

\begin{figure*}[t]
\centering
\includegraphics[width=0.8\textwidth]{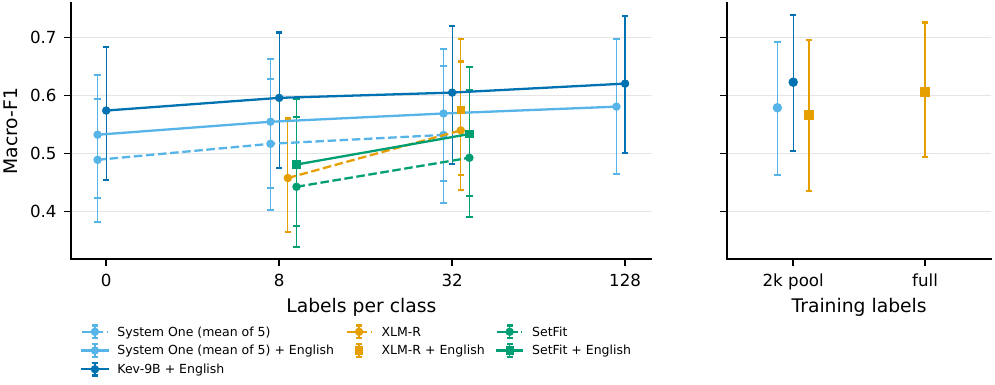}
\caption{Learning curves up to the full training sets.}
\label{fig:appcurves}
\end{figure*}

\begin{figure*}[t]
\centering
\includegraphics[width=\textwidth]{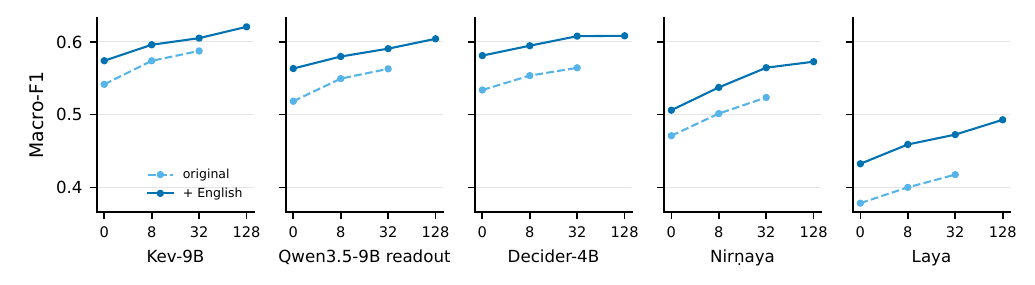}
\caption{Learning curves for each \sone{} model.}
\label{fig:permodel}
\end{figure*}

Table~\ref{tab:perdataset} reports test macro-F1 per dataset for the \sone{} systems, Tables~\ref{tab:perdatasetenc} and~\ref{tab:perdatasetbig} for the encoders, and Table~\ref{tab:devperdataset} the \sone{} systems on the selection half of the development data. Full-training XLM-R exceeds Kev-9B at 32 labels per class on DCM Tamil offensive, BanTH and RUHSOLD, while Kev-9B scores higher on Filipino and TRAC-1. On Hinglish-TOP and MeSent, full training scores below 32-label XLM-R with English, so these larger-budget runs do not improve consistently over the few-label runs. On the 2,000-label pool, XLM-R predicts a single class on BanTH. We report these runs as they came out of the frozen protocol and use them only as descriptive references. Figure~\ref{fig:appcurves} extends the learning curves to 128 labels per class, the full pools and the full training sets. Figure~\ref{fig:permodel} shows the curves for each model.

\begin{table*}[t]
\centering
\setlength{\tabcolsep}{4pt}
\begin{tabular}{lcccccc}
\toprule
Dataset & Re-centred & + English & Refit 32 & Refit 2k & Kev-9B 32 & Kev-9B 2k \\
\midrule
SentiMix Hinglish & 0.608 & 0.641 & 0.668 & 0.671 & 0.720 $\pm$ 0.006 & 0.718 \\
SentiMix Spanglish & 0.492 & 0.505 & 0.511 & 0.510 & 0.531 $\pm$ 0.010 & 0.519 \\
MeSent & 0.526 & 0.611 & 0.616 & 0.620 & 0.648 $\pm$ 0.006 & 0.654 \\
DCM Tamil sentiment & 0.267 & 0.307 & 0.311 & 0.317 & 0.338 $\pm$ 0.006 & 0.346 \\
DCM Tamil offensive & 0.181 & 0.214 & 0.247 & 0.266 & 0.247 $\pm$ 0.001 & 0.308 \\
BanTH & 0.520 & 0.546 & 0.555 & 0.559 & 0.562 $\pm$ 0.003 & 0.556 \\
RUHSOLD & 0.371 & 0.425 & 0.459 & 0.471 & 0.522 $\pm$ 0.008 & 0.541 \\
TRAC-1 & 0.460 & 0.489 & 0.529 & 0.532 & 0.590 $\pm$ 0.005 & 0.591 \\
Filipino & 0.704 & 0.728 & 0.729 & 0.730 & 0.763 $\pm$ 0.002 & 0.763 \\
EkoHate & 0.463 & 0.463 & 0.505 & 0.539 & 0.529 $\pm$ 0.016 & 0.578 \\
Hinglish-TOP & 0.487 & 0.553 & 0.611 & 0.629 & 0.682 $\pm$ 0.002 & 0.706 \\
CSTOP & 0.571 & 0.632 & 0.784 & 0.820 & 0.811 $\pm$ 0.004 & 0.873 \\
X-RiSAWOZ & 0.684 & 0.710 & 0.750 & 0.752 & 0.772 $\pm$ 0.003 & 0.797 \\
\bottomrule
\end{tabular}
\caption{Test macro-F1 per dataset; refits at 32 per class average five draws.}
\label{tab:perdataset}
\end{table*}

\begin{table*}[t]
\centering
\setlength{\tabcolsep}{4pt}
\begin{tabular}{@{}lcccccc@{}}
\toprule
 & \multicolumn{2}{c}{8 per class} & \multicolumn{4}{c}{32 per class} \\
\cmidrule(lr){2-3}\cmidrule(l){4-7}
Dataset & XLM-R & SetFit, English & XLM-R & XLM-R, English & SetFit & SetFit, English \\
\midrule
SentiMix Hinglish & 0.464 & 0.550 & 0.596 & 0.640 & 0.533 & 0.621 \\
SentiMix Spanglish & 0.393 & 0.425 & 0.429 & 0.418 & 0.389 & 0.402 \\
MeSent & 0.454 & 0.514 & 0.477 & 0.563 & 0.483 & 0.568 \\
DCM Tamil sentiment & 0.277 & 0.247 & 0.327 & 0.319 & 0.290 & 0.293 \\
DCM Tamil offensive & 0.217 & 0.219 & 0.291 & 0.299 & 0.264 & 0.284 \\
BanTH & 0.487 & 0.490 & 0.550 & 0.528 & 0.511 & 0.537 \\
RUHSOLD & 0.336 & 0.357 & 0.500 & 0.508 & 0.474 & 0.470 \\
TRAC-1 & 0.368 & 0.395 & 0.446 & 0.486 & 0.391 & 0.432 \\
Filipino & 0.606 & 0.624 & 0.661 & 0.668 & 0.652 & 0.667 \\
EkoHate & 0.438 & 0.474 & 0.565 & 0.603 & 0.582 & 0.579 \\
Hinglish-TOP & 0.484 & 0.458 & 0.456 & 0.625 & 0.314 & 0.424 \\
CSTOP & 0.606 & 0.689 & 0.845 & 0.899 & 0.719 & 0.775 \\
X-RiSAWOZ & 0.734 & 0.747 & 0.790 & 0.793 & 0.785 & 0.796 \\
\bottomrule
\end{tabular}
\caption{Encoder test macro-F1 per dataset.}
\label{tab:perdatasetenc}
\end{table*}

\begin{table}[t]
\centering
\begin{tabular}{@{}lcc@{}}
\toprule
Dataset & 2,000 labels & Full \\
\midrule
SentiMix Hinglish & 0.691 & 0.726 \\
SentiMix Spanglish & 0.289 & 0.531 \\
MeSent & 0.601 & 0.488 \\
DCM Tamil sentiment & 0.175 & 0.297 \\
DCM Tamil offensive & 0.331 & 0.478 \\
BanTH & 0.417$^\dagger$ & 0.775 \\
RUHSOLD & 0.676 & 0.747 \\
TRAC-1 & 0.567 & 0.555 \\
Filipino & 0.733 & 0.713 \\
EkoHate & 0.617 & 0.714 \\
Hinglish-TOP & 0.444 & 0.307 \\
CSTOP & 0.823 & 0.817 \\
X-RiSAWOZ & 0.770 & 0.764 \\
\bottomrule
\multicolumn{3}{@{}l}{$^\dagger$ predicts a single class.} \\
\end{tabular}
\caption{XLM-R with larger budgets, original input.}
\label{tab:perdatasetbig}
\end{table}

\begin{table*}[t]
\centering
\setlength{\tabcolsep}{4pt}
\begin{tabular}{lcccccc}
\toprule
Dataset & Re-centred & + English & Refit 32 & Refit 2k & Kev-9B 32 & Kev-9B 2k \\
\midrule
SentiMix Hinglish & 0.563 & 0.583 & 0.614 & 0.611 & 0.651 $\pm$ 0.006 & 0.652 \\
SentiMix Spanglish & 0.471 & 0.472 & 0.477 & 0.482 & 0.494 $\pm$ 0.004 & 0.501 \\
MeSent & 0.518 & 0.591 & 0.605 & 0.618 & 0.669 $\pm$ 0.014 & 0.676 \\
DCM Tamil sentiment & 0.243 & 0.309 & 0.314 & 0.312 & 0.357 $\pm$ 0.009 & 0.338 \\
DCM Tamil offensive & 0.159 & 0.205 & 0.250 & 0.265 & 0.249 $\pm$ 0.008 & 0.306 \\
BanTH & 0.523 & 0.534 & 0.541 & 0.551 & 0.552 $\pm$ 0.002 & 0.557 \\
RUHSOLD & 0.356 & 0.412 & 0.461 & 0.462 & 0.515 $\pm$ 0.012 & 0.496 \\
TRAC-1 & 0.447 & 0.479 & 0.511 & 0.512 & 0.571 $\pm$ 0.003 & 0.569 \\
Filipino & 0.678 & 0.718 & 0.713 & 0.715 & 0.738 $\pm$ 0.009 & 0.749 \\
EkoHate & 0.471 & 0.478 & 0.522 & 0.556 & 0.538 $\pm$ 0.016 & 0.578 \\
Hinglish-TOP & 0.389 & 0.468 & 0.563 & 0.603 & 0.613 $\pm$ 0.003 & 0.630 \\
CSTOP & 0.574 & 0.652 & 0.799 & 0.832 & 0.814 $\pm$ 0.002 & 0.896 \\
X-RiSAWOZ & 0.697 & 0.718 & 0.755 & 0.756 & 0.769 $\pm$ 0.008 & 0.772 \\
\bottomrule
\end{tabular}
\caption{Development macro-F1 per dataset.}
\label{tab:devperdataset}
\end{table*}

\section{Post-freeze Experiments}
\label{app:postfreeze}

After inspecting the frozen test results, we fixed a separate protocol before running these experiments. They are post-freeze and descriptive and do not change the confirmatory results. Encoder input variants were chosen on development data, the in-context test sample was drawn without reading test labels, and the intervals use the bootstrap of Appendix~\ref{app:protocol}.

The first experiment trains both encoders with 128 labels per class, on the same three label draws that the refit uses at this budget, which give \PFlabelsMin{} to \PFlabelsMax{} labelled messages per dataset. XLM-R and SetFit keep their recipes for 32 labels per class (Appendix~\ref{app:baselines}), once on the original messages and once with the English translation. For each encoder family, the comparator is the input variant with the highest selection-half macro-F1, averaged over the 11 target datasets and the three draws, with ties going to the original input. This choice was made before any test score of these runs was computed. Both families chose the combined input, XLM-R with \PFdevXjoint{} against \PFdevXraw{} and SetFit with \PFdevSjoint{} against \PFdevSraw{}.

Table~\ref{tab:pfeone} gives the test results. Kev-9B with the refit reaches \PFkev{}, and XLM-R with English \PFcompXval{}, a difference of \PFmarginX{} \PFmarginXci{}. The two means are nearly equal at this budget. Kev-9B scores higher on \PFwinsX{} of the 11 target datasets. XLM-R scores higher on BanTH, RUHSOLD and DCM Tamil offensive, the datasets on which full training also pulled ahead, and on DCM Tamil sentiment and X-RiSAWOZ. The mean of Kev-9B exceeds that of SetFit with English by \PFmarginS{} \PFmarginSci{}. The five-model mean reaches \PFmeanFive{}, a difference of \PFmeanFiveMarginX{} \PFmeanFiveMarginXci{} to XLM-R with English. Across the three draws, the mean per-dataset standard deviation is \PFsdKev{} for Kev-9B, against \PFsdX{} for XLM-R and \PFsdS{} for SetFit with English, and \PFsdXraw{} and \PFsdSraw{} for the two encoders on the original input.

\begin{table*}[t]
\centering
\setlength{\tabcolsep}{4pt}
\begin{tabular}{@{}lcccccc@{}}
\toprule
Dataset & Labels & Kev-9B & XLM-R & XLM-R, English & SetFit & SetFit, English \\
\midrule
SentiMix Hinglish & 384 & 0.721 & 0.647 & 0.684 & 0.595 & 0.666 \\
SentiMix Spanglish & 384 & 0.513 & 0.487 & 0.501 & 0.460 & 0.465 \\
MeSent & 384 & 0.653 & 0.539 & 0.597 & 0.502 & 0.606 \\
DCM Tamil sentiment & 600 & 0.355 & 0.375 & 0.398 & 0.340 & 0.362 \\
DCM Tamil offensive & 618 & 0.298 & 0.330 & 0.364 & 0.301 & 0.324 \\
BanTH & 256 & 0.530 & 0.551 & 0.625 & 0.566 & 0.606 \\
RUHSOLD & 629 & 0.540 & 0.606 & 0.619 & 0.541 & 0.551 \\
TRAC-1 & 384 & 0.590 & 0.489 & 0.526 & 0.412 & 0.489 \\
Filipino & 256 & 0.763 & 0.716 & 0.746 & 0.714 & 0.740 \\
EkoHate & 512 & 0.575 & 0.634 & 0.649 & 0.623 & 0.665 \\
Hinglish-TOP & 1,582 & 0.704 & 0.488 & 0.602 & 0.293 & 0.384 \\
CSTOP & 884 & 0.894 & 0.830 & 0.860 & 0.676 & 0.705 \\
X-RiSAWOZ & 584 & 0.799 & 0.803 & 0.817 & 0.808 & 0.815 \\
\midrule
Mean, 11 targets & & 0.622 & 0.580 & 0.622 & 0.523 & 0.568 \\
\bottomrule
\end{tabular}
\caption{Post-freeze test macro-F1 per dataset with 128 labels per class.}
\label{tab:pfeone}
\end{table*}

The second experiment asks whether the same labelled examples help as much as demonstrations in the prompt \citep{brown2020language}. The model is the Qwen3.5-9B-Base backbone, read out exactly like our Qwen3.5-9B readout system, with the same question, options, option order and letter scores, and with no refit or re-centring. Before each test message, the prompt shows labelled messages from the first label draw at 8 labels per class, each followed by its answer option. We retrieve them by the cosine similarity of normalized LaBSE embeddings of the original texts \citep{liu-etal-2022-makes}, leaving out any whose normalized text matches the test message. We use all of them when there are at most 48, and otherwise the 48 most similar, with ties broken by message identifier. They are ordered from least to most similar, the test message comes last, and the instruction begins with ``Answer for the last message in the context.'' One version shows the original messages, and one shows each message with its English translation, with the same demonstrations in both. Two controls use the same prompt without demonstrations. No prompt exceeded 32,768 tokens, so no demonstration was removed for length. A label-blind timing run projected 4.8 GPU-hours for the full test sets, above the budget of 4.5 that the protocol set, so we applied its pre-specified random subsample of at most 4,500 messages per dataset, which shortens only Hinglish-TOP and X-RiSAWOZ. No message failed, and the four passes took \PFiclHours{} GPU-hours.

Table~\ref{tab:pfetwo} reports the results per dataset. All systems are scored on the same \PFiclScored{} messages, and both refits use the first label draw and the combined input. With English, in-context learning reaches \PFiclDual{}, against \PFqwenRefit{} for the refit of the same backbone (difference \PFdualVsRefit{} \PFdualVsRefitci{}) and \PFkevRefitEight{} for Kev-9B with the refit (difference \PFdualVsKev{} \PFdualVsKevci{}). The refit scores higher on \PFrefitWins{} of the 11 target datasets, and in-context learning on CSTOP, X-RiSAWOZ, DCM Tamil offensive and RUHSOLD. In-context learning also reads about ten times as many tokens per message, \PFiclDualTok{} against \PFzeroDualTok{} without demonstrations. Relative to the same prompt without them, demonstrations add \PForigVsZero{} \PForigVsZeroci{} with the original input and \PFdualVsZero{} \PFdualVsZeroci{} with English, and adding English to in-context learning gains \PFdualVsOrig{} \PFdualVsOrigci{}. Without demonstrations, the new prompt format scores like our zero-shot readout, with a difference of \PFzeroVsRzero{} \PFzeroVsRzeroci{}.

\begin{table*}[t]
\centering
\setlength{\tabcolsep}{4pt}
\begin{tabular}{@{}lccccccc@{}}
\toprule
Dataset & \multicolumn{2}{c}{In context} & \multicolumn{2}{c}{No demonstrations} & Zero-shot & \multicolumn{2}{c}{Refit} \\
\cmidrule(lr){2-3}\cmidrule(lr){4-5}\cmidrule(lr){6-6}\cmidrule(l){7-8}
 & Original & + English & Original & + English & Qwen & Qwen & Kev-9B \\
\midrule
SentiMix Hinglish & 0.669 & 0.667 & 0.502 & 0.529 & 0.501 & 0.710 & 0.716 \\
SentiMix Spanglish & 0.535 & 0.529 & 0.488 & 0.508 & 0.499 & 0.546 & 0.540 \\
MeSent & 0.499 & 0.517 & 0.388 & 0.541 & 0.423 & 0.630 & 0.641 \\
DCM Tamil sentiment & 0.296 & 0.300 & 0.207 & 0.236 & 0.219 & 0.339 & 0.331 \\
DCM Tamil offensive & 0.272 & 0.297 & 0.227 & 0.278 & 0.201 & 0.255 & 0.235 \\
BanTH & 0.333 & 0.522 & 0.435 & 0.524 & 0.457 & 0.562 & 0.546 \\
RUHSOLD & 0.531 & 0.530 & 0.395 & 0.454 & 0.408 & 0.500 & 0.499 \\
TRAC-1 & 0.494 & 0.492 & 0.507 & 0.558 & 0.518 & 0.537 & 0.556 \\
Filipino & 0.525 & 0.673 & 0.674 & 0.716 & 0.716 & 0.738 & 0.751 \\
EkoHate & 0.436 & 0.475 & 0.351 & 0.323 & 0.315 & 0.476 & 0.477 \\
Hinglish-TOP & 0.562 & 0.602 & 0.485 & 0.569 & 0.451 & 0.638 & 0.680 \\
CSTOP & 0.806 & 0.838 & 0.623 & 0.673 & 0.596 & 0.755 & 0.797 \\
X-RiSAWOZ & 0.795 & 0.803 & 0.739 & 0.758 & 0.731 & 0.772 & 0.770 \\
\midrule
Mean, 11 targets & 0.526 & 0.567 & 0.471 & 0.531 & 0.475 & 0.585 & 0.593 \\
\bottomrule
\end{tabular}
\caption{Post-freeze test macro-F1 with 8 labels per class and the first label draw.}
\label{tab:pfetwo}
\end{table*}

\section{Calibration and Coverage}
\label{app:calibration}

\begin{figure}[t]
\centering
\includegraphics[width=\linewidth]{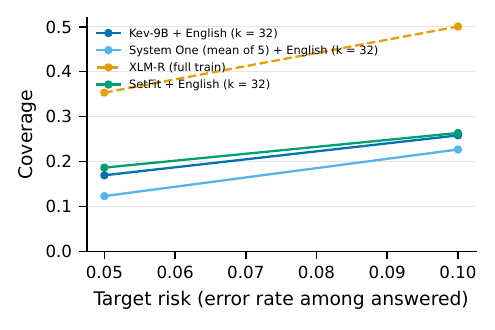}
\caption{Coverage at each target error rate on test.}
\label{fig:coverage}
\end{figure}

Table~\ref{tab:calibration} gives expected calibration error with 15 bins and the Brier score. Figure~\ref{fig:coverage} shows the test coverage at each target error rate when a system defers its low-confidence messages. Thresholds chosen on the tuning half transfer unreliably: the realized error on the selection half exceeds a 10\% target in about two thirds of model--dataset cells.

\begin{table*}[t]
\centering
\begin{tabular}{@{}lcccccc@{}}
\toprule
 & \multicolumn{3}{c}{Expected calibration error $\downarrow$} & \multicolumn{3}{c}{Brier score $\downarrow$} \\
\cmidrule(lr){2-4}\cmidrule(l){5-7}
Model & Zero-shot & Re-centred & Refit & Zero-shot & Re-centred & Refit \\
\midrule
Kev-9B & 0.109 & 0.165 & 0.116 & 0.476 & 0.564 & 0.493 \\
Qwen3.5-9B readout & 0.084 & 0.088 & 0.076 & 0.518 & 0.535 & 0.471 \\
Decider-4B & 0.149 & 0.155 & 0.109 & 0.515 & 0.553 & 0.480 \\
Nirṇaya & 0.254 & 0.198 & 0.067 & 0.660 & 0.649 & 0.515 \\
Laya & 0.283 & 0.184 & 0.073 & 0.805 & 0.733 & 0.590 \\
\bottomrule
\end{tabular}
\caption{Calibration on the target datasets.}
\label{tab:calibration}
\end{table*}

\section{Explorations on Development Data}
\label{app:negative}

Table~\ref{tab:explorations} reports the development effects of the alternatives we evaluated and did not keep. The nine ideas in the first part of the table and self-distillation are compared with the original input under EM recalibration. Routing, the faithfulness gate, the two heads on hidden states and the retrieved precedents are compared with the re-centred original input, neutral option names with the same input under development-set re-centring, late fusion with the refit on the combined input, and EM with re-centring. Routing kept most of the translation gain while translating only part of the messages.

\begin{table*}[t]
\centering
\setlength{\tabcolsep}{4pt}
\begin{tabular}{@{}lccl@{\hspace{6pt}}p{4.2cm}@{}}
\toprule
Idea & Effect & CI & Draws & Why not kept \\
\midrule
Spelling normalisation & $-$0.011 & -- & 1 & hurts \\
Native script & +0.008 & -- & 1 & small gain \\
Dictionary glosses & +0.005 & -- & 1 & small gain \\
Glosses with negation scope & +0.006 & -- & 1 & small gain \\
Translated spans in brackets & +0.023 & -- & 1 & below full translation \\
Bilingual option names & $-$0.020 & -- & 1 & hurts \\
Injected English-gloss hidden states & +0.007 & -- & 1 & small gain \\
Language steering vectors & $-$0.000 & -- & 1 & no gain \\
Decision-state mean shift & $-$0.008 & -- & 1 & hurts \\
\bottomrule
\end{tabular}

\vspace{4pt}

\begin{tabular}{@{}lccl@{\hspace{6pt}}p{4.2cm}@{}}
\toprule
Idea & Effect & CI & Draws & Why not kept \\
\midrule
Routing to translation (60\%) & +0.043 & [0.037, 0.049] & 1 & below full translation \\
Self-distillation from English & +0.010 & -- & 1 & unstable across models \\
Faithfulness-gated English & +0.047 & [0.040, 0.054] & 1 & no gain over English \\
English-teacher head on states & +0.020 & [0.016, 0.026] & 1 & below English input \\
Linear head on hidden states & +0.032 & [0.027, 0.038] & 5 & below the affine refit \\
Retrieved labelled precedents & +0.021 & -- & 1 & below the label refits \\
Neutral option names & $-$0.002 & [$-$0.008, 0.001] & 1 & no gain \\
Late fusion of both inputs & $-$0.022 & [$-$0.028, $-$0.016] & 5 & below the refit on both inputs \\
EM prior re-estimation & $-$0.043 & [$-$0.050, $-$0.037] & 1 & below re-centring \\
\bottomrule
\end{tabular}
\caption{Development-only ideas that were not kept.}
\label{tab:explorations}
\end{table*}

\section{Compute}
\label{app:compute}

All runs used two NVIDIA A100 40GB GPUs. Table~\ref{tab:cost} gives the inference cost per system in GPU-seconds per 1,000 messages, with translation included where it is used. The final test run, including the encoder retraining, took about \TestGPUh{} GPU-hours. The post-freeze experiments of Appendix~\ref{app:postfreeze} took 15.3 GPU-hours, 11.0 for the encoders and 4.3 for in-context learning.

\begin{table*}[t]
\centering
\begin{tabular}{lccc}
\toprule
System & Classifier & Translation & Total \\
\midrule
Kev-9B & 18.9 & 0 & 18.9 \\
Kev-9B with English & 20.8 & 359.0 & 379.8 \\
Kev-4B & 12.0 & 0 & 12.0 \\
Kev-4B with English & 12.4 & 359.0 & 371.4 \\
Gemma-3-27B & 96.6 & 0 & 96.6 \\
XLM-R & 0.36 & 0 & 0.36 \\
XLM-R with English & 0.36 & 359.0 & 359.4 \\
SetFit & 1.1 & 0 & 1.1 \\
SetFit with English & 1.1 & 359.0 & 360.1 \\
\bottomrule
\end{tabular}
\caption{Inference cost per 1,000 messages.}
\label{tab:cost}
\end{table*}

\end{document}